\documentclass[lettersize,journal]{IEEEtran}
\usepackage{amsmath,amsfonts}
\usepackage{algorithm}
\usepackage{algpseudocode}
\usepackage{algorithm}
\usepackage{enumitem}
\usepackage{array}
\usepackage{amssymb}
\usepackage[caption=false,font=normalsize,labelfont=sf,textfont=sf]{subfig}
\usepackage{textcomp}
\usepackage{stfloats}
\usepackage{url}
\usepackage{verbatim}
\usepackage{graphicx}
\usepackage{cite}
\usepackage{xcolor}
\usepackage{booktabs}
\usepackage{multirow}
\usepackage{makecell}
\usepackage{threeparttable}
\usepackage[percent]{overpic}
\usepackage[colorlinks=true, %
			linkcolor=blue,  %
			citecolor=blue,  %
			urlcolor=black   %
			]{hyperref}

\newcommand{\blueeqref}[1]{{\color{blue}\eqref{#1}}}

\NewDocumentCommand{\bluesubref}{ m m }{%
	\hyperref[{#1}]{{\color{blue}\ref*{#1}#2}}%
}

\algrenewcommand\algorithmicindent{1.0em}
\algrenewcommand\algorithmicrequire{\textbf{Input:}}
\algrenewcommand\algorithmicensure{\textbf{Output:}}

\makeatletter
\renewcommand{\fnum@algorithm}{\fname@algorithm~\thealgorithm:}
\makeatother

\begin{document}
	
\title{ST-Planner: A Reliable and Efficient Spatiotemporal Local Planner for Unmanned Ground Vehicles in Dynamic Environments}

\author{Jiadong~Yang,
	Ming~Yang,
	Xu~Wen,
	Xiaofeng~Han,
	and~Tao~Chao
	\thanks{This work is supported by the National Natural Science Foundation of China under Grant 62273119. \textit{(Corresponding author: Tao Chao)}}%
	\thanks{The authors are with the Control and Simulation Center, and National Key Laboratory of Modeling and Simulation for Complex Systems, Harbin Institute of Technology, Harbin 150000, China (e-mail: chaotao2000@163.com)}
}



\maketitle

\begin{abstract}
	
	Dynamic obstacles change the free space available to unmanned ground vehicles (UGVs) over time, requiring planners to coordinate path geometry with traversal timing. This letter presents ST-Planner, a hierarchical spatiotemporal local planner based on a spatiotemporal Euclidean signed distance field (ST-ESDF). By unifying static and predicted dynamic occupancy, the ST-ESDF provides the signed distance to obstacles, its spatial gradient, and its temporal derivative at a given position and time. The front end uses kinodynamic path search to account for vehicle motion constraints. At each search node, it adjusts the angular-velocity sampling range and motion primitive duration based on obstacle clearance and its rate of change. The back end derives analytical gradients of the safety cost from the ST-ESDF to jointly optimize trajectory shape and segment durations. In simulations, ST-Planner achieved success rates of $75\%$--$100\%$, mean planning times of $3.40$--$10.72\,\mathrm{ms}$, and root-mean-square jerk values of $0.38$--$0.67\,\mathrm{m/s^3}$. Real-world navigation experiments with a differential-drive UGV further demonstrated its practical utility in dynamic environments.
	
\end{abstract}


\section{Introduction}

Motion planning is essential for unmanned ground vehicles (UGVs). Despite substantial progress in static environments, reliable and efficient navigation in crowded dynamic environments requires coordinating trajectory shape and traversal timing. Three challenges remain. 
First, existing spatiotemporal representations, including corridors~\cite{dingSafeTrajectoryGeneration2019} and time-indexed distance fields~\cite{quanStateTimeSpaceApproach2025}, provide limited support for jointly exploiting spatial and temporal distance gradients in both path search and trajectory optimization. 
Second, fixed-sampling kinodynamic search~\cite{wangAutonomousFlightsDynamic2021} may
incur redundant expansions by neglecting local variations in obstacle clearance and its rate of change.
Third, existing methods for joint shape and timing optimization~\cite{chenFlyingDynamicScenes2024}\cite{hanEfficientSpatialTemporalTrajectory2024} evaluate avoidance costs and gradients on a per-obstacle basis, making their computational cost dependent on the number of obstacles.

\begin{figure}[!t]
	\centering
	\includegraphics[width=1.0\linewidth]{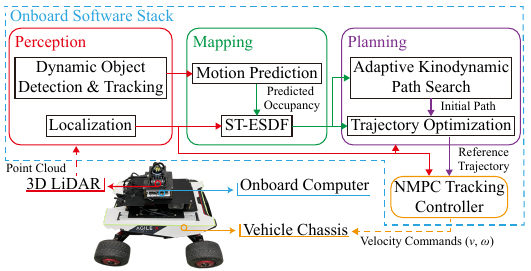}
	\caption{System overview of ST-Planner. LiDAR point clouds support localization and dynamic object detection and tracking. The onboard computer performs perception, mapping, and planning, while the NMPC controller generates vehicle velocity commands.}
	\label{fig:System-Overview}
	
\end{figure}

To address these challenges, we present ST-Planner, a hierarchical spatiotemporal local planning framework for UGVs, as illustrated in Fig.~\ref{fig:System-Overview}. The framework aims to balance navigation reliability, planning efficiency, and trajectory quality in dynamic environments. The main contributions are as follows:

\begin{enumerate}
	\item We propose a spatiotemporal Euclidean signed distance field (ST-ESDF) to provide obstacle distances and their spatiotemporal gradients through a unified representation of static and predicted dynamic occupancy.
	
	\item We develop an adaptive kinodynamic path search that leverages obstacle clearance, spatiotemporal distance gradients, and clearance rates to adapt the angular-velocity sampling range and motion primitive duration.
	
	\item We derive analytical safety cost gradients for joint optimization of trajectory shape and segment durations. This formulation incorporates the ST-ESDF temporal derivative to capture distance variations at fixed spatial positions, while replacing per-obstacle distance and gradient evaluations with field queries.
	
\end{enumerate}

Extensive simulations and real-world experiments demonstrate the navigation reliability, planning efficiency, and trajectory smoothness of ST-Planner. The code will be released to support reproducibility.

\section{Related Work}
\label{chap:related works}

\subsection{Spatiotemporal Environment Representation}

Spatiotemporal corridors explicitly delineate feasible regions in dynamic environments. Ding et al.~\cite{dingSafeTrajectoryGeneration2019} construct semantic corridors in $s$--$l$--$t$ space for trajectories with fixed segment durations. Chen et al.~\cite{chenRASTRiskAwareSpatioTemporal2023} generate risk-aware cuboid corridors using particle-based collision risk predictions, while Huang et al.~\cite{huangSafeIntervalMotion2025} construct corridors through safe time intervals and spatiotemporal inflation. However, tying trajectory segments to corridor validity intervals complicates the joint optimization of trajectory shape and timing. Distance fields provide obstacle distances and spatial gradients for motion planning. For dynamic environments, Zhu et al.~\cite{zhuOnlineStateTimeTrajectory2022} combine a time-indexed ESDF with velocity obstacles. Finean et al.~\cite{fineanMotionPlanningDynamic2023} construct composite distance fields from predicted object positions, while Quan et al.~\cite{quanStateTimeSpaceApproach2025} construct layered ESDFs through local distance updates. Beyond time-indexed distance queries, the proposed ST-ESDF explicitly combines the spatial gradient and temporal derivative of distance into a unified spatiotemporal gradient to guide path search and trajectory optimization.

\subsection{Motion Planning in Dynamic Environments}

Motion planning methods in dynamic environments can be broadly categorized into learning-based and conventional approaches. SARL~\cite{chenCrowdRobotInteractionCrowdAware2019} employs attention-based interaction modeling for value-based action selection. NavRL~\cite{xuNavRLLearningSafe2025} combines PPO-based velocity control with a velocity-obstacle-based safety layer. NeuPAN~\cite{hanNeuPANDirectPoint2025} integrates learned distance features extracted from raw LiDAR points with MPC for end-to-end navigation. These approaches primarily focus on action selection or state-control optimization, with limited emphasis on jointly optimizing continuous trajectory shape and timing under higher-order smoothness objectives.

Conventional planners explicitly model the environment and vehicle motion. SIPP~\cite{phillipsSIPPSafeInterval2011} and its kinodynamic extension~\cite{aliSafeIntervalPath2023} exploit safe time intervals for path search, but their paths may require refinement for smooth motion. Optimization-based methods improve trajectory quality while handling dynamic obstacles via constraints or penalties. Brito et al.~\cite{britoModelPredictiveContouring2019} incorporate prediction-based collision constraints into MPCC, while Jian et al.~\cite{jianDynamicControlBarrier2023} employ D-CBF constraints. Han et al.~\cite{hanEfficientSpatialTemporalTrajectory2024} jointly optimize polynomial trajectories and time allocation using safe corridors for static obstacles and signed-distance penalties for dynamic obstacles. However, inadequate consideration of predicted obstacle motion during initialization may yield avoidance directions and arrival times incompatible with feasible spatiotemporal passages, complicating subsequent optimization. To mitigate this issue, hierarchical planners account for obstacle motion during front-end search before back-end trajectory optimization. Wang et al.~\cite{wangAutonomousFlightsDynamic2021} check collisions against predicted obstacle positions during kinodynamic path search, followed by B-spline optimization to improve smoothness and motion feasibility. Chen et al.~\cite{chenFlyingDynamicScenes2024} use dynamic path search to initialize joint optimization of trajectory nodes and segment durations under time-varying obstacle uncertainty. Topology-guided methods further reduce initialization sensitivity by exploring distinct avoidance maneuvers. TEB~\cite{rosmannIntegratedOnlineTrajectory2017} jointly optimizes discrete poses and inter-pose time intervals for candidates in distinct spatial topological classes, while T-MPC~\cite{degrootTopologyDrivenParallelTrajectory2025} generates guidance trajectories in distinct spatiotemporal homotopy classes for parallel MPC optimization.

\section{Problem Formulation}
\label{chap:problem_formulation}

Given the initial and goal states $\mathbf{x}_s$ and $\mathbf{x}_g$, the static obstacle region $\mathcal{O}_s$, and the dynamic obstacle region $\mathcal{O}_d(t)$, we seek a motion-feasible and collision-free trajectory. Exploiting the differential flatness of the unicycle model~\cite{tangDifferentialFlatnessbasedKinematic2009}, we select the planar position $\mathbf{r}(t)=[x(t),y(t)]^\top\in\mathbb{R}^2$ as the flat output, thereby implicitly satisfying the kinematic equality constraints. The planning problem is formulated as

\begin{subequations}
	\label{eq:problem}
	\begin{align}
		\min_{\mathbf{r}(t),\,T}\quad
		& J(\mathbf{r}(t),T), \label{eq:objective}\\
		\text{s.t.}\quad
		& \mathbf{x}(t)\in\mathcal{X},\
		\mathbf{u}(t)\in\mathcal{U},
		&& \forall t\in[0,T], \label{eq:feasibility}\\
		& \mathcal{B}(\mathbf{x}(t))
		\cap\big(\mathcal{O}_s\cup\mathcal{O}_d(t)\big)
		=\varnothing,
		&& \forall t\in[0,T], \label{eq:safety}\\
		& \mathbf{x}(0)=\mathbf{x}_s,\quad
		\mathbf{x}(T)=\mathbf{x}_g. \label{eq:boundary}
	\end{align}
\end{subequations}

Here, the vehicle state $\mathbf{x}(t)$ and control input $\mathbf{u}(t)$ are reconstructed from $\mathbf{r}(t)$ and its finite-order time derivatives. $T$ denotes the trajectory duration. The sets $\mathcal{X}$ and $\mathcal{U}$ specify admissible states and control inputs, respectively, while $\mathcal{B}(\mathbf{x}(t))$ denotes the vehicle footprint. The user-defined objective $J(\cdot)$ typically penalizes trajectory roughness and execution time. Given limited perception and uncertain future obstacle motion, we focus on local trajectory planning. We conservatively approximate the rectangular vehicle footprint using $N_c$ circumscribed disks, each covering an equal longitudinal section. The longitudinal offset and radius of disk $i$ are

\begin{equation}
	\label{eq:vehicle_disks_offset_radius}
	l_i = \frac{2i-N_c-1}{2N_c}L_v,
	\quad
	\rho_i = \sqrt{\left(\frac{L_v}{2N_c}\right)^2+\left(\frac{W_v}{2}\right)^2},
\end{equation}

where $L_v$ and $W_v$ denote the vehicle length and width, respectively. The center of disk $i$ in the global frame is

\begin{equation}
	\label{eq:vehicle_disks_center}
	\mathbf{c}_i  
	=\mathbf r+l_i
	[\cos\theta,\sin\theta]^\top
	=\mathbf{r} + \eta l_i
	\frac{\dot{\mathbf r}}{\|\dot{\mathbf r}\|},
	\quad i=1,\ldots,N_c .
\end{equation}

Here, $\theta$ denotes the vehicle heading, and $\eta\in\{-1,1\}$ indicates reverse or forward motion, respectively. The second equality holds only when $\|\dot{\mathbf r}\|>0$.

\section{Methodology}

\subsection{Spatiotemporal Euclidean Signed Distance Field}

\begin{figure}[!t]
	\centering
	\includegraphics[width=1.0\linewidth]{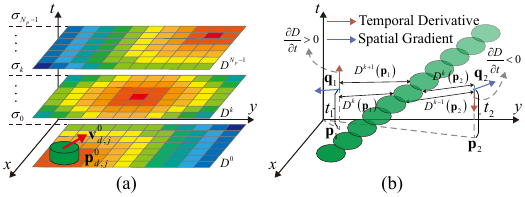}
	\caption{Illustration of the ST-ESDF.
		(a) Time-indexed ESDF layers with initial dynamic occupancy (green cylinder).
		(b) Predicted spatiotemporal occupancy (green ellipses) and query points $\mathbf q_1=[\mathbf p_1^\top,t_1]^\top$ and $\mathbf q_2=[\mathbf p_2^\top,t_2]^\top$, where $t_1\in(\sigma_k,\sigma_{k+1})$ and $t_2\in(\sigma_{k-1},\sigma_k)$.
		Blue and brown arrows indicate spatial gradients and temporal derivative signs, respectively.}
		
	\label{fig:ST-ESDF}
	
\end{figure}

We construct an ST-ESDF to unify static and predicted dynamic occupancy. Let $\mathbf{p}_{d,j}^{0}\in\mathbb{R}^{2}$ and $\mathbf{v}_{d,j}^{0}\in\mathbb{R}^{2}$ denote the position and velocity of dynamic obstacle $j$ at the reference time $t_0$, respectively. Under a constant-velocity model, its predicted position over the horizon $T_p$ is given by

\begin{equation}
	\label{eq:cv_pred}
	\mathbf{p}_{d,j}(t)=\mathbf{p}_{d,j}^{0}+(t-t_0)\mathbf{v}_{d,j}^{0}, \quad
	t\in[t_0,t_0+T_p].
\end{equation}

We discretize the prediction horizon into $N_p=\lfloor T_p/r_t\rfloor+1$ temporal layers at intervals of $r_t$. Layer $k\in\{0,1,\ldots,N_p-1\}$ corresponds to time $\sigma_k=t_0+kr_t$, with predicted obstacle position $\mathbf{p}_{d,j}^k=\mathbf{p}_{d,j}(\sigma_k)$. Each layer comprises a two-dimensional occupancy grid with spatial resolution $r_s$, covering a local region of extent $l_s$ centered at the current vehicle position. The occupied set in layer $k$ is defined as

\begin{equation}
	\label{eq:time_cell_obs}
	\mathcal{O}^k=\mathcal{O}_s \cup \bigcup_{j=1}^{N_d} \mathcal{O}_{d,j}^{k}.
\end{equation}

Here, $\mathcal{O}_s$ is shared across all layers, $\mathcal{O}_{d,j}^{k}$ denotes the predicted occupancy of obstacle $j$ in layer $k$, and $N_d$ is the number of dynamic obstacles. Dynamic occupancy is determined from predicted positions and safety envelopes without requiring precise obstacle geometry. The two-dimensional ESDFs constructed from these occupancy grids form $\mathcal{D}_{\mathrm{ST}}=\{D^0,D^1,\ldots,D^{N_p-1}\}$, as shown in Fig.~\bluesubref{fig:ST-ESDF}{a}. Given a spatiotemporal query point $\mathbf{q}=[x,y,t]^\top$ with spatial position $\mathbf{p}=[x,y]^\top$, bilinear spatial interpolation and linear temporal interpolation yield the signed distance $D(\mathbf{q})$ and its spatiotemporal gradient

\begin{equation}
	\label{eq:st_grad}
	\nabla_{\mathbf{q}}D(\mathbf{q})
	=
	\left[
	\nabla_{\mathbf{p}}D(\mathbf{q})^\top,\,
	\frac{\partial D(\mathbf{q})}{\partial t}
	\right]^\top.
\end{equation}

The spatial gradient $\nabla_{\mathbf{p}}D$ characterizes distance variations with spatial position, whereas the temporal derivative $\partial D/\partial t$ captures distance variations over time at a fixed spatial position, as illustrated in Fig.~\bluesubref{fig:ST-ESDF}{b}. Let $D^k(\mathbf{p})$ denote the bilinearly interpolated distance in layer $k$. For $t\in(\sigma_k,\sigma_{k+1})$, the temporal derivative follows directly from linear interpolation between adjacent layers:

\begin{equation}
	\label{eq:dist_time_grad}
	\frac{\partial D(\mathbf{q})}{\partial t}
	=
	\frac{D^{k+1}(\mathbf{p})-D^k(\mathbf{p})}{r_t},
	\quad k=0,\ldots,N_p-2.
\end{equation}

Positive (negative) temporal derivatives indicate increasing (decreasing) signed distances to obstacles at the fixed query position. Queries beyond the final temporal layer use the last ESDF layer with the temporal derivative set to zero.

\subsection{Adaptive Expansion-Based Kinodynamic Path Search}
\label{chap:adaptive_expansion_kino_astar}

\begin{figure}[!t]
	\centering
	\includegraphics[width=1.0\linewidth]{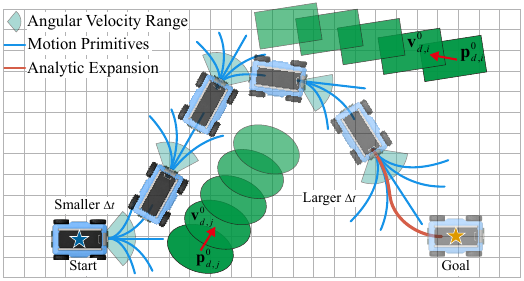}
	
	\caption{Kinodynamic search with adaptive angular velocity sampling and primitive durations. Green shapes denote dynamic obstacles, red arrows indicate their velocities, and opacity encodes time.}
	
	\label{fig:Adaptive-Kino-Path}
	
\end{figure}

\begin{algorithm}[t]
	\caption{Local Search Termination and Path Selection}
	\label{alg:local_search_termination}
	\begin{algorithmic}[1]
		\Require current node $n_c$, horizon candidate $n_h$,
		goal state $\mathbf{x}_g$, local range $l_s$,
		time horizon $T_p$
		
		\Ensure returned path, updated horizon candidate $n_h$, or failure
		
		\If{\Call{ReachGoal}{$n_c$} $\vee$ \Call{AnalyticExpand}{$n_c$}}
		\State \Return \Call{RetrievePath}{$n_c$}
		\ElsIf{\Call{ExceedLocalRange}{$n_c$}}
		\State \Return \Call{RetrievePath}{$n_c$}
		\ElsIf{\Call{ExceedSearchTime}{}}
		\State \Return \Call{RetrievePath}{$n_h$}
		\textbf{if} $n_h \neq \varnothing$, \textbf{else} Failure
		\ElsIf{\Call{ExceedTimeHorizon}{$n_c$}}
		\State $n_h \gets$ \Call{UpdateHorizonNode}{$n_h,n_c$}
		\State \textbf{continue}
		\EndIf
	\end{algorithmic}
\end{algorithm}

Our path search is built upon the Hybrid A* framework~\cite{dolgovPathPlanningAutonomous2010}. To account for velocity-dependent reachability and passage timing, each search node stores the vehicle state and arrival time as

\begin{equation}
	\label{eq:node_def}
	n=(\mathbf{s}_n,t_n), \quad \mathbf{s}_n=[x_n,y_n,\theta_n,v_n]^\top,
\end{equation}

and is indexed by $\mathcal{I}(n)=(i_x,i_y,i_{\theta},i_v)$, where $i_v=\left\lfloor \frac{v_n-v_{\min}}{r_v} \right\rfloor$, with $v_{\min}$ and $r_v$ denoting the lower velocity bound and velocity resolution, respectively. To mitigate the additional search cost of velocity discretization, we develop the adaptive expansion strategy illustrated in Fig.~\ref{fig:Adaptive-Kino-Path}.

\subsubsection{Node Expansion and Termination Conditions}

Given the control input $\mathbf{u}=[a,\omega]^\top$, where $a$ and $\omega$ denote linear acceleration and angular velocity, semi-implicit Euler integration propagates node $n$ over duration $\Delta t$ to obtain child node $n'$ with arrival time $t_{n'}=t_n+\Delta t$. The root node’s arrival time is set to the scheduled trajectory start time $t_s$. Collision checking queries the ST-ESDF at each sampled state's disk centers and arrival time. Alg.~\ref{alg:local_search_termination} summarizes the termination and path selection rules. Dubins curves are used for analytic expansion, and the horizon candidate with the lowest total search cost is retained.

\subsubsection{Adaptive Angular Velocity Sampling Range}

ST-ESDF distances and gradients guide adaptive angular velocity sampling to reduce redundant expansions. For disk-center query $\mathbf{q}_n^i=[\mathbf{c}_i^\top(n),t_n]^\top$ from~\blueeqref{eq:vehicle_disks_center}, the signed clearance is $d_i=D(\mathbf{q}_n^i)-\rho_i$. We define the distance-based risk weight as

\begin{equation}
	\label{eq:dist_risk_weight}
	\alpha_i =
	\mathrm{clip}\left(
	\frac{d_{\mathrm{warn}} - d_i}
	{d_{\mathrm{warn}} - d_{\mathrm{safe}}},
	0,1
	\right).
\end{equation}

The warning and safety distance thresholds satisfy $d_{\mathrm{warn}}>d_{\mathrm{safe}}$, and $\mathrm{clip}(z,a,b)$ constrains $z$ to $[a,b]$. The clearance rate assuming straight-line motion is estimated as

\begin{equation}
	\label{eq:vehicle_dynamic_dist_grad}
	\dot d_i =
	\nabla_{\mathbf{p}}D(\mathbf{q}_n^i)^\top
	\left(v_n[\cos\theta_n,\sin\theta_n]^\top\right)
	+ \frac{\partial D(\mathbf{q}_n^i)}{\partial t}.
\end{equation}

Positive (negative) $\dot d_i$ indicates increasing (decreasing) clearance. The approach-risk indicator is $\beta_i=\alpha_i\mathrm{clip}(-\dot d_i/\dot d_{\max},0,1)$, where $\dot d_{\max}>0$ is a reference rate of distance change. To favor turns that increase local obstacle clearance, we center the angular velocity sampling interval at

\begin{equation}
	\label{eq:omega_prune_center}
	\omega_c =
	\mathrm{clip}\left(
	k_{\omega c}
	\frac{\sum_{i=1}^{N_c}\alpha_i
		\nabla_{\mathbf{p}}D(\mathbf{q}_n^i)^\top \mathbf{v}_{\omega,i}}
	{\sum_{i=1}^{N_c}\alpha_i+\epsilon},
	-\omega_{\max},\omega_{\max}
	\right),
\end{equation}

where $\mathbf{v}_{\omega,i}=l_i[-\sin\theta_n,\cos\theta_n]^\top$ is the disk-center velocity induced by unit angular velocity, $k_{\omega c}$ is the center-shift gain, $\omega_{\max}$ is the angular velocity limit, and $\epsilon>0$ prevents division by zero. The interval half-width contracts with the maximum approach risk:

\begin{equation}
	\label{eq:omega_prune_width}
	h_{\omega} = \omega_{\max}(1-k_{\omega s} \beta_{\max}),
	\quad
	\beta_{\max} = \max_{i=1,\cdots,N_c} \beta_i,
\end{equation}

where $k_{\omega s}\in(0,1)$ is the contraction coefficient. Filtering the uniformly sampled set $\Omega_0$ by $\mathcal{I}_\omega(n)=[\omega_c-h_\omega,\omega_c+h_\omega]\cap[-\omega_{\max},\omega_{\max}]$ and retaining the straight-line candidate yields

\begin{equation}
	\label{eq:adaptive_omega_prune}
	\Omega_c(n)=
	\{\omega_j \in \Omega_0 \mid \omega_j \in \mathcal{I}_{\omega}(n)\}
	\cup\{0\}.
\end{equation}

Linear acceleration is sampled uniformly over $[a_{\min},a_{\max}]$.

\subsubsection{Adaptive Primitive Duration}

From the clearance rates in~\blueeqref{eq:vehicle_dynamic_dist_grad}, we define the distance-trend factor as

\begin{equation}
	\label{eq:node_distance_trend}
	\gamma_n =
	\min_{1\le i\le N_c}
	\mathrm{clip}\left(\frac{\dot d_i}{\dot{d}_{\max}},-1,1\right).
\end{equation}

The adaptive primitive duration is

\begin{equation}
	\label{eq:adaptive_duration}
	\Delta t =
	\mathrm{clip}\left(
	(1+k_t\gamma_n)\Delta t_0,\Delta t_{\min},\Delta t_{\max}
	\right),
\end{equation}

where $\Delta t_0$ is the nominal duration, $k_t\in(0,1)$ is a tuning coefficient, and $\Delta t_{\min}$ and $\Delta t_{\max}$ are the duration bounds. Primitives shorten to refine expansion when any disk loses clearance and lengthen to reduce expansions when all disks gain clearance. If the global goal is not reached, the selected path determines the local terminal conditions for trajectory optimization. The path is then resampled at uniform time intervals of $r_{\mathrm{sample}}$ to initialize the waypoint sequence $\mathcal{W}=\{\mathbf{w}_1,\ldots,\mathbf{w}_{M+1}\}$ and segment durations $\mathbf T=[T_1,\ldots,T_M]^\top$, where $\mathbf w_m=[x_m,y_m]^\top$ and $M$ denotes the number of trajectory segments.

\subsection{Joint Optimization of Trajectory Shape and Timing}
\label{chap:ST-ESDF-Guided-Trajectory-Optimization}

Given waypoints $\mathcal W$ and time allocation $\mathbf T$, we parameterize the trajectory using $M$ quintic polynomial segments ($n_p=5$):

\begin{equation}
	\label{eq:piecewise_traj}
	\mathbf r_m(\tau)=\mathbf C_m^\top\boldsymbol{\beta}(\tau),
	\quad \tau\in[0,T_m],\quad m=1,\ldots,M,
\end{equation}

where $\boldsymbol{\beta}(\tau)=[1,\tau,\ldots,\tau^{n_p}]^\top$ and $\mathbf C_m\in\mathbb R^{(n_p+1)\times 2}$ denote the polynomial basis and coefficient matrix, respectively. We define the cumulative time $t=\sum_{j=1}^{m-1}T_j+\tau$ and the stacked coefficient matrix $\mathbf C=[\mathbf C_1^\top,\ldots,\mathbf C_M^\top]^\top\in\mathbb R^{M(n_p+1)\times 2}$. For brevity, we consider fixed-direction motion and follow Han et al.~\cite{hanEfficientSpatialTemporalTrajectory2024} to handle zero-speed
singularities at direction reversals. With prescribed endpoint states, MINCO optimality conditions~\cite{wangGeometricallyConstrainedTrajectory2022} yield $\mathbf C=\mathbf C(\mathcal W_{\mathrm{in}},\mathbf T)$, implicitly satisfying boundary and inter-segment continuity constraints; $\mathcal W_{\mathrm{in}}=\{\mathbf w_2,\ldots,\mathbf w_M\}$ denotes the intermediate waypoints. Accordingly, the local trajectory optimization problem is formulated as

\begin{subequations}
	\label{eq:traj_opt_problem}
	\begin{align}
		\min_{\mathcal W_{\mathrm{in}},\,\mathbf T}\quad
		&S(\mathcal W_{\mathrm{in}},\mathbf T)
		=
		\int_0^{T_\Sigma}
		\mathbf r^{(s)}(t)^\top
		\mathbf Q_{\mathrm{sm}}
		\mathbf r^{(s)}(t)\,\mathrm dt
		+\lambda_t T_\Sigma,
		\label{eq:traj_opt_problem_a}\\
		\mathrm{s.t.}\quad
		&T_m>0,\quad m=1,\ldots,M,
		\label{eq:traj_opt_problem_b}\\
		&\mathbf g\!\left(
		\mathbf r(t),\dot{\mathbf{r}}(t),\ddot{\mathbf{r}}(t),t
		\right)\preceq\mathbf 0,
		\quad \forall t\in[0,T_\Sigma].
		\label{eq:traj_opt_problem_c}
	\end{align}
\end{subequations}

Here, $s=3$ specifies the squared-jerk cost; $T_\Sigma=\sum_{m=1}^{M}T_m$, $\mathbf Q_{\mathrm{sm}}\in\mathbb R^{2\times2}$, and $\lambda_t>0$ denote the total execution time, symmetric positive-definite smoothness weight matrix, and time weight, respectively. The constraint vector $\mathbf g=[\mathbf g_{\mathrm{dyn}}^\top,\mathbf g_{\mathrm{safe}}^\top]^\top$ comprises vehicle dynamic and safety constraints. With $g_\ell$ denoting the scalar dynamic constraint indexed by $\ell\in\{v,a,\omega\}$, the dynamic constraint vector is

\begin{equation}
	\label{eq:kinodyamic_constraints}
	\mathbf g_{\mathrm{dyn}}
	=
	\left[
	v^2-v_{\max}^2,
	a^2-a_{\max}^2,
	\omega^2-\omega_{\max}^2
	\right]^\top
	\preceq\mathbf 0,
\end{equation}

where $v$, $a$, and $\omega$ denote linear velocity, longitudinal acceleration, and angular velocity derived from the flat output and its derivatives, with respective magnitude limits $v_{\max}$, $a_{\max}$, and $\omega_{\max}$.

\subsubsection{Spatiotemporal Safety Constraint}

The spatiotemporal query for disk $i$ in~\blueeqref{eq:vehicle_disks_center} at elapsed time $t$ is $\mathbf q_i(t)=[\mathbf c_i^\top(t),t_s+t]^\top$. The safety constraint is

\begin{equation}
	\label{eq:safe_constraint}
	g_{\mathrm{safe},i}(\mathbf r,\dot{\mathbf r},t)
	=
	\rho_i+d_{\mathrm{safe}}-D(\mathbf q_i)
	\leq0,
	\quad i=1,\ldots,N_c.
\end{equation}

The prescribed clearance margin holds when $\mathbf g_{\mathrm{safe}}=[g_{\mathrm{safe},1},\ldots,g_{\mathrm{safe},N_c}]^\top\preceq\mathbf0$. For fixed-direction segments with $\|\dot{\mathbf r}\|>0$, the disk-center expression and ST-ESDF gradient yield the following derivatives wherever $D$ is differentiable:

\begin{subequations}
	\label{eq:safe_constraint_grad}
	\begin{align}
		\nabla_{\mathbf r}g_{\mathrm{safe},i}
		&=-\nabla_{\mathbf p}D(\mathbf q_i),\\
		\nabla_{\dot{\mathbf r}}g_{\mathrm{safe},i}
		&=-\eta l_i
		\left(
		\frac{\mathbf I}{\|\dot{\mathbf r}\|}
		-\frac{\dot{\mathbf r}\dot{\mathbf r}^\top}
		{\|\dot{\mathbf r}\|^3}
		\right)
		\nabla_{\mathbf p}D(\mathbf q_i),\\
		\frac{\partial g_{\mathrm{safe},i}}{\partial t}
		&=-\frac{\partial D(\mathbf q_i)}{\partial t}.
	\end{align}
\end{subequations}

Here, $\mathbf I$ is the two-dimensional identity matrix. Spatial derivatives capture clearance variations with position and velocity direction, whereas the temporal partial derivative captures the effect of predicted obstacle motion at fixed $\mathbf r$ and $\dot{\mathbf r}$.

\subsubsection{Penalty Formulation and Discretization}

We discretize each segment $m$ into $N_s$ equal time intervals, with local and cumulative sample times $\tau_{m,k}=\frac{k}{N_s}T_m$ and $t_{m,k}= \sum_{j=1}^{m-1}T_j+\tau_{m,k}$, respectively ($k=0,\ldots,N_s$). Let $g_{\ell,m,k}$ and $g_{\mathrm{safe},m,k,i}$ denote the scalar dynamic and disk safety constraint residuals at sample $(m,k)$, respectively. Applying the $C^2$ cubic penalty $L(x)=\max(0,x)^3$ and trapezoidal quadrature gives

\begin{equation}
	\label{eq:penalty_cost}
	\begin{aligned}
		P(\mathcal W_{\mathrm{in}},\mathbf T)
		&= \sum_{m=1}^{M}\sum_{k=0}^{N_s}
		\frac{T_m}{N_s}\varpi_k\Phi_{m,k}, \\
		\Phi_{m,k}
		&= \sum_{\ell\in\{v,a,\omega\}}
		\lambda_\ell L(g_{\ell,m,k})
		+ \lambda_{\mathrm{safe}}\sum_{i=1}^{N_c}
		L(g_{\mathrm{safe},m,k,i}).
	\end{aligned}
\end{equation}

Here, $\varpi_0=\varpi_{N_s}=1/2$ and $\varpi_k=1$ otherwise, while $\lambda_\ell>0$ and $\lambda_{\mathrm{safe}}>0$ denote the dynamic and safety penalty weights, respectively. Adding $P$ to the objective relaxes the inequalities $\mathbf g\preceq\mathbf 0$ in~\blueeqref{eq:traj_opt_problem_c}.

\begin{figure}[!t]
	\centering
	\includegraphics[width=1.0\linewidth]{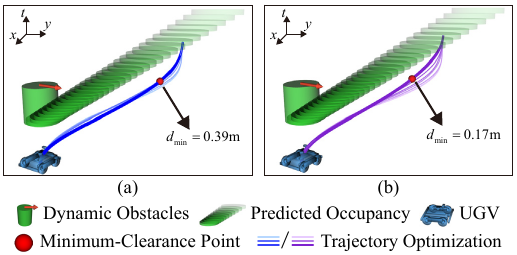}
	
	\caption{Effect of the ST-ESDF temporal derivative on trajectory optimization. (a) Full gradient. (b) Temporal-derivative contribution omitted. Predicted occupancy and trajectory iterates are shown in $x$-$y$-$t$ space. Darker curves indicate later iterations, thick curves denote final trajectories, and red markers indicate where the minimum sampled clearance $d_{\min}$ occurs.}
	
	\label{fig:ST-ESDF-Opt}
	
\end{figure}

\subsubsection{Gradient Propagation and Numerical Optimization}

Let $\mathbf r_{m,k}^{(d)}=\mathbf r_m^{(d)}(\tau_{m,k})$ denote the $d$th derivative at sample $(m,k)$. Coefficient gradients follow from the chain rule using constraint gradients and $L'$. At fixed $\mathbf C$, the direct duration gradient is

\begin{equation}
	\label{eq:penalty_grad_T}
	\begin{aligned}
		\left.\nabla_{\mathbf T}P\right|_{\mathbf C}
		&=
		\sum_{m,k}\frac{\varpi_k}{N_s}
		\Biggl[
		\Phi_{m,k}\mathbf e_m\\
		&\quad+
		\tau_{m,k}
		\sum_{d=0}^{2}
		\left(
		\nabla_{\mathbf r_{m,k}^{(d)}}\Phi_{m,k}
		\right)^\top
		\mathbf r_{m,k}^{(d+1)}\mathbf e_m\\
		&\quad+
		T_m\frac{\partial\Phi_{m,k}}{\partial t}
		\boldsymbol\chi_{m,k}
		\Biggr],
	\end{aligned}
\end{equation}

where $\mathbf e_m\in\mathbb R^M$ is the $m$th standard basis vector, and the global query time gradient is

\begin{equation}
	\label{eq:global_time_grad_T}
	\boldsymbol\chi_{m,k}
	=
	\nabla_{\mathbf T}t_{m,k}
	=
	\left[
	\mathbf1_{m-1}^\top,
	\frac{k}{N_s},
	\mathbf0_{M-m}^\top
	\right]^\top.
\end{equation}

The three terms in~\blueeqref{eq:penalty_grad_T} arise from variations in integration weights, local sampling times, and global query times, respectively. With trajectory position and derivatives fixed, only the safety penalty depends explicitly on global time:

\begin{equation}
	\label{eq:safe_penalty_grad_t}
	\frac{\partial\Phi_{m,k}}{\partial t}
	=
	-\lambda_{\mathrm{safe}}
	\sum_{i=1}^{N_c}
	L'(g_{\mathrm{safe},m,k,i})
	\frac{\partial D}{\partial t}
	\big(\mathbf q_i(t_{m,k})\big).
\end{equation}

Through $\boldsymbol{\chi}_{m,k}$, the ST-ESDF temporal derivative couples the safety penalty to the current and all preceding segment durations, guiding passage timing. In the example shown in Fig.~\ref{fig:ST-ESDF-Opt}, including this derivative leads to earlier passage and greater minimum sampled clearance. Analytical gradients of $S$ are combined with those of $P$. Following MINCO~\cite{wangGeometricallyConstrainedTrajectory2022}, we propagate coefficient gradients to $\mathcal W_{\mathrm{in}}$ and $\mathbf T$, enforcing positive durations via the diffeomorphism $T_m=\psi(\xi_m)$, where $\psi:\mathbb R\to\mathbb R_{>0}$. The resulting penalized problem is

\begin{equation}
	\label{eq:unconstrained_optimization}
	\begin{aligned}
		\min_{\mathcal W_{\mathrm{in}},\,\boldsymbol{\xi}}\quad
		&J\left(\mathcal W_{\mathrm{in}},\mathbf T(\boldsymbol{\xi})\right)
		=S(\mathcal W_{\mathrm{in}},\mathbf T(\boldsymbol{\xi}))
		+P(\mathcal W_{\mathrm{in}},\mathbf T(\boldsymbol{\xi})).
	\end{aligned}
\end{equation}

We solve~\blueeqref{eq:unconstrained_optimization} using L-BFGS with analytical gradients.


\section{Experiments and Results}
\label {chap:experiments and results}

\subsection{Experimental Setup}

\subsubsection{Implementation Details}
\label {chap:implementation details}

All simulations are conducted on an Intel Core i7-12700 CPU. The ST-ESDF covers the search region and is updated upon new observations, asynchronously with trajectory planning. Local trajectories are replanned at $20\,\mathrm{Hz}$ and tracked by an acados-based NMPC controller~\cite{verschuerenAcadosModularOpensource2022}. Four threads are used to parallelize ESDF layer construction and constraint evaluation. We set $(l_s,r_s)=(6,0.2)\,\mathrm{m}$ and $(T_p,r_t)=(6,0.2)\,\mathrm{s}$. The vehicle is modeled using $N_c=3$ disks with $d_{\mathrm{safe}}=0.4\,\mathrm{m}$. The search uses five uniformly sampled candidates for each control input. The adaptive expansion parameters are
$d_{\mathrm{warn}}=0.8\,\mathrm{m}$, $\dot{d}_{\max}=1.0\,\mathrm{m/s}$, $(k_{\omega c},k_{\omega s},k_t)=(0.7,0.8,0.3)$, and $(\Delta t_0,\Delta t_{\min},\Delta t_{\max}) =(0.8,0.6,1.0)\,\mathrm{s}$. For trajectory optimization, we set $r_{\mathrm{sample}}=0.4\,\mathrm{s}$, $N_s=5$, $\mathbf{Q}_{\mathrm{sm}}=\mathbf{I}_2$, $\lambda_t=2$, $\lambda_v=\lambda_a=5$, $\lambda_\omega=10$, and $\lambda_{\mathrm{safe}}=30$.

\subsubsection{Simulation Platform and Scenarios}

\begin{figure}[t]
	\centering
	\includegraphics[width=1.0\linewidth]{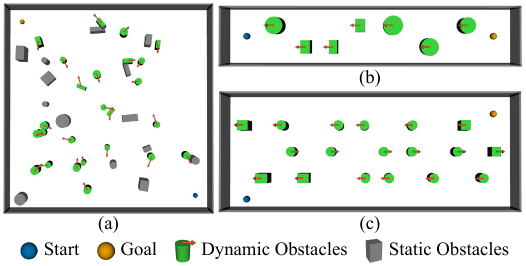}
	
	\caption{Simulation scenarios in the Hard setting: (a) unstructured mixed motion, (b) constrained corridor, and (c) cross-flow interaction. Red arrows indicate obstacle motion directions. Representative Easy and Hard trials are shown in the supplementary video.}
	
	\label{fig:experimental_scene}
	
\end{figure}

\begin{table}[t]
	\centering

	\caption{Simulation scenario parameters. Obstacle counts are given as ``static/dynamic'', with boundary walls excluded from the static counts.}
	
	\label{tab:scenario_settings}
	\small
	\setlength{\tabcolsep}{3pt}
	\renewcommand{\arraystretch}{1.15}
	\begin{tabular}{@{}lccc@{}}
		\toprule
		\shortstack{Scene / size\\
			($\mathrm{m}\times\mathrm{m}$)}
		& Difficulty
		& \shortstack{Obstacle count\\(Static / Dynamic)}
		& \shortstack{Speed range\\($\mathrm{m/s}$)} \\
		\midrule
		
		\multirow{2}{*}{
			\shortstack[l]{Mixed motion\\  $30 \times 30$}}
		& Easy & $11$ / $15$ & $0.5 - 0.9$ \\
		& Hard & $14$ / $25$ & $0.7 - 1.2$ \\
		\midrule
		
		\multirow{2}{*}{
			\shortstack[l]{Corridor\\ $30 \times 6$}}
		& Easy & $0$ / $9$ & $0.7$ \\
		& Hard & $0$ / $7$ & $0.7$ \\
		\midrule
		
		\multirow{2}{*}{
			\shortstack[l]{Cross-flow\\ $12 \times 30$}}
		& Easy & $0$ / $8$ & $0.6$ \\
		& Hard & $0$ / $18$ & $0.7 - 1.2$ \\
		
		\bottomrule
	\end{tabular}
\end{table}

We developed a lightweight differential-drive UGV simulator employing fourth-order Runge--Kutta integration and first-order velocity response dynamics with a time constant of $0.1\,\mathrm{s}$. The vehicle footprint measures $0.6\,\mathrm{m}\times0.5\,\mathrm{m}$, with motion limits of $v_{\max}=2\,\mathrm{m/s}$, $\omega_{\max}=1\,\mathrm{rad/s}$, and $a_{\max}=1.5\,\mathrm{m/s^2}$. We evaluate three scenarios at two difficulty levels. The mixed-motion scenario includes straight and circular obstacle trajectories at both levels. From Easy to Hard, corridor obstacles switch from moving with the UGV to moving against it, and the number of cross-flow rows increases from one to three. Fig.~\ref{fig:experimental_scene} illustrates the three scenarios in the Hard setting. Detailed scenario configurations are summarized in Table~\ref{tab:scenario_settings}.

\subsection{Comparative Experiments}

\begin{table*}[t]
	\centering
	\caption{Quantitative comparison of different methods in three dynamic scenarios under the Easy and Hard settings. MV and TCT are computed over successful trials only. $\uparrow$ and $\downarrow$ indicate that higher and lower values are preferred, respectively. The best result under each setting is highlighted in bold.}
	
	\label{tab:quantitative_comparison}
	
	\renewcommand{\arraystretch}{0.95}
	\setlength{\tabcolsep}{3pt}
	
	\resizebox{\textwidth}{!}{%
		\begin{tabular}
			{l|l| ccccc | ccccc}
			\toprule
			
			\multirow{2}{*}{\textbf{Scenario}} &
			\multirow{2}{*}{\textbf{Method}} &
			\multicolumn{5}{c|}{\textbf{Easy}} &
			\multicolumn{5}{c}{\textbf{Hard}} \\
			
			\cmidrule(lr){3-7}
			\cmidrule(lr){8-12}
			
			& &
			\makecell{SR\\(\%) $\uparrow$} &
			\makecell{MV\\($\mathrm{m/s}$) $\uparrow$} &
			\makecell{TCT\\($\mathrm{s}$) $\downarrow$} &
			\makecell{J-RMS\\($\mathrm{m/s^3}$) $\downarrow$} &
			\makecell{Planning Time\\($\mathrm{ms}$) $\downarrow$} &
			
			\makecell{SR\\(\%) $\uparrow$} &
			\makecell{MV\\($\mathrm{m/s}$) $\uparrow$} &
			\makecell{TCT\\($\mathrm{s}$) $\downarrow$} &
			\makecell{J-RMS\\($\mathrm{m/s^3}$) $\downarrow$} &
			\makecell{Planning Time\\($\mathrm{ms}$) $\downarrow$} \\
			
			\midrule
			
			\multirow{7}{*}
			{\makecell[c]{Unstructured\\Mixed Motion}}
			& NeuPAN
			& 35.00 & 1.29 & 28.11 & 1.31 & 20.67 (28.48)
			& 2.00  & 1.27 & 32.27 & 1.63 & 21.73 (29.29) \\
			
			& NeuPAN-vel
			& 73.00 & 1.43 & 27.75 & 1.13 & 20.75 (28.66)
			& 33.00 & 1.43 & 29.60 & 1.49 & 21.58 (27.91) \\
			
			& TEB
			& 79.00 & \textbf{1.63} & 24.26 & 2.41 & 23.21 (51.00)
			& 61.00 & \textbf{1.58} & 25.56 & 2.86 & 23.83 (49.57) \\
			
			& T-MPC
			& 70.00 & 1.58 & 27.49 & 1.38 & 25.86 (50.94)
			& 28.00 & 1.49 & 29.00 & 1.57 & 26.40 (52.24) \\
			
			& Dftpav*
			& 98.00 & 1.61 & 24.03 & 0.39 & 7.22 (16.66)
			& 70.00 & 1.56 & 25.11 & 0.65 & 15.74 (35.15) \\
			
			& ST-Planner$^{-\mathrm{AE}}$
			& 87.00 & 1.62 & \textbf{23.50} & 0.41 & 4.00 (7.18)
			& 62.00 & 1.56 & \textbf{24.96} & 0.64 & 13.61 (35.52) \\
			
			& ST-Planner
			& \textbf{100.00} & 1.61 & 23.89 & \textbf{0.38} & \textbf{3.40 (6.60)}
			& \textbf{75.00} & 1.56 & 25.64 & \textbf{0.58} & \textbf{6.78 (21.43)} \\
			
			\midrule
			
			\multirow{7}{*}
			{\makecell[c]{Confined\\Corridor}}
			& NeuPAN
			& 36.00 & 1.39 & 19.32 & 1.43 & 60.69 (91.72)
			& 3.00  & 1.21 & 23.20 & 4.19 & 46.27 (93.18) \\
			
			& NeuPAN-vel
			& 61.00 & 1.38 & 20.00 & 1.61 & 60.11 (93.04)
			& 18.00 & 1.14 & 26.21 & 3.99 & 50.25 (92.12) \\
			
			& TEB
			& 91.00 & 1.49 & 19.16 & 2.98 & 12.59 (34.34)
			& 72.00 & \textbf{1.56} & \textbf{18.19} & 2.77 & 14.67 (43.76) \\
			
			& T-MPC
			& 96.00 & 1.16 & 26.76 & 1.14 & 12.97 (17.86)
			& 13.00 & 1.36 & 23.77 & 1.06 & 13.43 (\textbf{18.97}) \\
			
			& Dftpav*
			& 99.00 & 1.51 & 18.02 & 0.54 & 9.21 (19.34)
			& 96.00  & 1.43 & 20.05 & 0.89 & 15.72 (35.61) \\
			
			& ST-Planner$^{-\mathrm{AE}}$
			& \textbf{100.00} & \textbf{1.53} & 17.65 & 0.53 & 7.46 (8.80)
			& 96.00 & 1.48 & 19.23 & 0.79 & 11.79 (23.52) \\
			
			& ST-Planner
			& \textbf{100.00} & \textbf{1.53} & \textbf{17.50} & \textbf{0.50} & \textbf{4.44 (7.69)}
			& \textbf{98.00} & 1.30 & 23.19 & \textbf{0.67} & \textbf{10.72} (22.32) \\
			
			\midrule
			
			\multirow{7}{*}
			{\makecell[c]{Cross-Flow\\Interaction}}
			& NeuPAN
			& 33.00 & 1.41 & 21.33 & 1.71 & 53.70 (89.15)
			& 3.00  & 1.39 & 23.33 & 2.83 & 43.12 (86.36) \\
			
			& NeuPAN-vel
			& 87.00 & 1.41 & 21.83 & 1.08 & 50.48 (89.24)
			& 60.00 & 1.40 & 25.19 & 1.72 & 51.27 (88.82) \\
			
			& TEB
			& 97.00 & \textbf{1.65} & \textbf{17.02} & 2.04 & 16.67 (30.44)
			& 89.00 & \textbf{1.58} & \textbf{18.82} & 2.59 & 20.18 (33.76) \\
			
			& T-MPC
			& 77.00 & 1.53 & 21.04 & 1.18 & 28.25 (51.93)
			& 39.00 & 1.43 & 22.82 & 1.35 & 28.38 (54.75) \\
			
			& Dftpav*
			& 97.00 & 1.57 & 18.20 & 0.43 & 6.70 (16.74)
			& 77.00 & 1.43 & 20.79 & 0.58 & 10.27 (22.06) \\
			
			& ST-Planner$^{-\mathrm{AE}}$
			& 95.00 & 1.57 & 18.04 & \textbf{0.37} & 3.87 (7.47)
			& 85.00 & 1.48 & 19.96 & \textbf{0.50} & 6.27 (15.42) \\
			
			& ST-Planner
			& \textbf{100.00} & 1.56 & 18.44 & 0.43 & \textbf{3.55 (6.96)}
			& \textbf{91.00} & 1.45 & 20.40 & 0.53 & \textbf{4.49 (9.86)} \\
			
			\bottomrule
		\end{tabular}%
	}
	
	\vspace{1mm}
	\parbox{\linewidth}{%
		\footnotesize
		\raggedright
		SR = success rate (collision-free goal attainment), MV = mean travel speed, TCT = task completion time,
		and J-RMS = root-mean-square jerk of executed trajectories.
		Planning times are reported as mean (95th percentile) over replanning cycles, excluding map construction and trajectory tracking.
	}
	
\end{table*}

\subsubsection{Baseline Configurations}

We compare ST-Planner with NeuPAN~\cite{hanNeuPANDirectPoint2025}, TEB~\cite{rosmannIntegratedOnlineTrajectory2017}, T-MPC~\cite{degrootTopologyDrivenParallelTrajectory2025}, and an adapted variant of Dftpav~\cite{hanEfficientSpatialTemporalTrajectory2024}. NeuPAN's DUNE network is retrained for the simulated vehicle dimensions, while NeuPAN-vel additionally incorporates scan-point velocities. TEB considers four homotopy candidates, and T-MPC employs acados as its solver. NeuPAN, NeuPAN-vel, TEB, and T-MPC follow global A* reference paths generated on the static map. To compare back-end obstacle avoidance formulations, Dftpav* integrates Dftpav's trajectory optimizer into ST-Planner while retaining the latter's front-end initialization and L-BFGS settings. Both planners search directly toward the final goal without global reference paths. All methods are evaluated with identical motion limits, a $6\,\mathrm{m}$ sensing radius, and four computing threads, with the remaining parameters tuned under the same experimental conditions.

\subsubsection{Quantitative Analysis}

We randomly generate $100$ obstacle maps per setting, with the results summarized in Table~\ref{tab:quantitative_comparison}. NeuPAN-vel consistently outperforms NeuPAN in success rate, suggesting the benefit of explicit velocity information, although both incur relatively high computational costs. TEB achieves higher MV in most settings, whereas T-MPC yields lower J-RMS than TEB but achieves success rates of only $13\%$--$39\%$ in the Hard settings. Dftpav* exhibits navigation reliability and trajectory smoothness comparable to those of ST-Planner but consistently incurs higher mean and 95th-percentile (P95) planning times. Across all settings, ST-Planner achieves mean planning times of $3.40$--$10.72\,\mathrm{ms}$, corresponding to reductions of $31.8\%$--$56.9\%$ relative to Dftpav*, owing to ST-ESDF queries rather than per-obstacle distance and gradient evaluations. ST-Planner achieves J-RMS values of $0.38$--$0.67\,\mathrm{m/s^3}$ and success rates of $100\%$ across all Easy settings and $75\%$--$98\%$ across the Hard settings. The relatively low success rate in the Hard mixed-motion scenario may reflect prediction errors arising from the constant-velocity assumption for turning obstacles. Compared with TEB, ST-Planner may trade traversal efficiency for improved navigation reliability through deceleration and detours.

\subsection{Ablation Study}

\begin{figure}[t]
	\centering
	\includegraphics[width=1.0\linewidth]{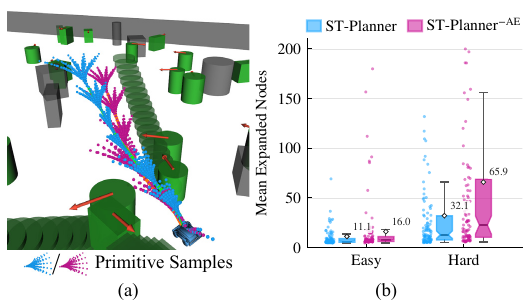}
	
	\caption{Ablation of adaptive expansion. 
		(a) Motion-primitive samples at $\delta t=0.08\,\mathrm{s}$ for ST-Planner (blue) and ST-Planner$^{-\mathrm{AE}}$ (magenta).
		(b) Expanded-node statistics in the Easy and Hard settings of the unstructured mixed-motion scenario. Scatter points represent individual trials, and white diamonds indicate group means.}
	
	\label{fig:ablation_study_result}
	
\end{figure}

To assess the contribution of adaptive expansion (AE), we disable the strategy described in Sec.~\ref{chap:adaptive_expansion_kino_astar}, yielding ST-Planner$^{-\mathrm{AE}}$. As illustrated in Fig.~\bluesubref{fig:ablation_study_result}{a}, AE suppresses redundant exploration by concentrating motion primitives in traversable regions. Fig.~\bluesubref{fig:ablation_study_result}{b} shows that AE reduces the mean number of expanded nodes from $16.0$ to $11.1$ in the Easy setting and from $65.9$ to $32.1$ in the Hard setting. As reported in Table~\ref{tab:quantitative_comparison}, AE reduces mean planning time by $8.3\%$--$50.2\%$ across all settings while consistently reducing P95 planning time. With AE, ST-Planner maintains or improves success rates across all settings, including an increase from $62\%$ to $75\%$ in the Hard mixed-motion scenario.

\subsection{Real-World Experiments}

\begin{figure*}[t]
	\centering
	\includegraphics[width=1.0\linewidth]{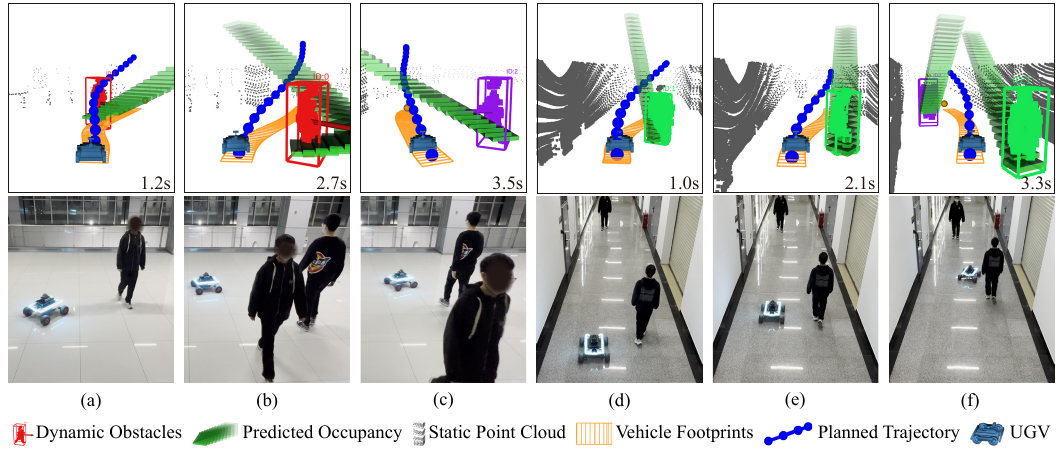}
	
	\caption{Real-world dynamic obstacle avoidance in an open area (a)--(c) and a narrow corridor (d)--(f). The upper and lower rows show $x$-$y$-$t$ planning visualizations and corresponding real-world scenes, respectively, with time along the vertical axis. Bounding-box colors distinguish tracked obstacles.}
	
	\label{fig:exp_real_samll_scene}
	
	\vspace{-4pt}
\end{figure*}

\begin{figure}[t]
	\centering
	\includegraphics[width=1.0\linewidth]{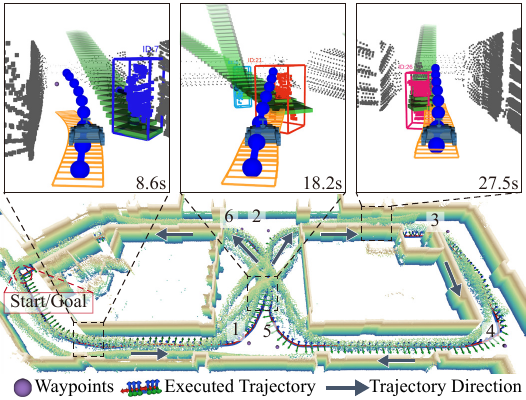}
	
	\caption{Long-distance indoor navigation ($113\,\mathrm{m}$) in a dynamic environment. The upper row shows representative obstacle avoidance maneuvers following the visualization conventions in Fig.~\ref{fig:exp_real_samll_scene}. The lower row shows the reconstructed map and executed trajectory, with numbered waypoints indicating the traversal order.}
	
	\label{fig:exp_real_large_scene}
	
	\vspace{-4pt}
\end{figure}

\begin{table}[t]
	\centering
	\caption{Quantitative results of real-world experiments.}
	\label{tab:real_world_results}
	
	\footnotesize
	\renewcommand{\arraystretch}{0.95}
	\setlength{\tabcolsep}{3pt}
	
	\begin{tabular}{lcccccc}
		\toprule
		\textbf{Scenario} &
		\makecell{\textbf{PL}\\(m)} &
		\makecell{\textbf{MV}\\(m/s)} &
		\makecell{\textbf{TCT}\\(s)} &
		\makecell{\textbf{J-RMS}\\(m/s$^3$)} &
		\makecell{\textbf{ST-ESDF}\\\textbf{Build Time}\\(ms)} &
		\makecell{\textbf{Planning}\\\textbf{Time}\\(ms)} \\
		\midrule
		Open Area   	& 7.40   & 1.11 & 6.85  & 1.06 & 3.68 (4.31) & 4.28 (17.37) \\
		Narrow Corridor & 10.00  & 1.15 & 8.67  & 1.53 & 3.97 (4.11) & 6.07 (24.70) \\
		Long-Distance 	& 113.00 & 1.55 & 73.04 & 1.16 & 3.61 (3.69) & 3.30 (23.85) \\
		\bottomrule
	\end{tabular}
	
	\vspace{1mm}
	\parbox{\columnwidth}{%
		\footnotesize
		PL = executed path length. ST-ESDF build times and planning times are reported as mean (95th percentile).
	}

\end{table}

Real-world experiments were conducted using a differential-drive UGV (Fig.~\ref{fig:System-Overview}) measuring $0.65\,\mathrm{m}\times0.6\,\mathrm{m}$, equipped with a Livox MID-360 LiDAR and a NUC 11 (Intel i5-1145G7). FAST-LIO2~\cite{xuFASTLIO2FastDirect2022} was employed for localization, while a LiDAR-based detection and tracking module provided dynamic object positions and velocities. All 10 trials in each scenario succeeded. The scenarios included obstacle avoidance in open areas and narrow corridors, as well as long-distance indoor navigation. The planner tuning parameters were retained from simulation, except that $l_s$ was reduced to $4\,\mathrm{m}$ for long-distance navigation to limit reliance on poorly observed areas. Fig.~\ref{fig:exp_real_samll_scene} illustrates spatiotemporal avoidance maneuvers, particularly adjustments in passage timing within the narrow corridor, while Fig.~\ref{fig:exp_real_large_scene} presents a $113\,\mathrm{m}$ navigation run along manually specified waypoints. As reported in Table~\ref{tab:real_world_results}, real-world J-RMS values ($1.06$--$1.53\,\mathrm{m/s^3}$) exceed those in simulation ($0.38$--$0.67\,\mathrm{m/s^3}$), potentially reflecting differences in actuator response and ground friction. Mean ST-ESDF construction times of $3.61$--$3.97\,\mathrm{ms}$ and P95 planning times of $17.37$--$24.70\,\mathrm{ms}$ demonstrate the feasibility of real-time onboard planning.

\section{Conclusion}
\label{chap: conclusion}

This letter presents ST-Planner, a hierarchical spatiotemporal local planner for UGV navigation in dynamic environments. The ST-ESDF integrates static and predicted dynamic occupancy into a unified representation, providing obstacle distances and their spatiotemporal gradients. Guided by the ST-ESDF, the kinodynamic front end adapts the angular velocity sampling range and primitive duration to improve search efficiency. The back end further exploits spatiotemporal distance gradients to jointly optimize trajectory shape and timing. Simulation and real-world experiments demonstrate the navigation reliability and computational efficiency of ST-Planner. Future work will incorporate multimodal motion prediction to better account for uncertainty in future obstacle motion.

\bibliographystyle{IEEEtran}
\bibliography{IEEEabrv,reference}

\end{document}